\documentclass[conference]{IEEEtran}
\IEEEoverridecommandlockouts 

\usepackage{amsmath,amssymb,amsthm}
\usepackage{bm}
\usepackage{graphicx}
\usepackage{booktabs}
\usepackage{multirow}
\usepackage{xcolor}
\usepackage[hidelinks]{hyperref}
\usepackage{cite}
\usepackage[T1]{fontenc}
\usepackage{tikz}
\usetikzlibrary{arrows.meta,decorations.markings,calc,positioning,patterns,
                 fit,backgrounds,shadows.blur}

\definecolor{steelblue}{RGB}{31,119,180}
\definecolor{mutedred}{RGB}{214,39,40}
\definecolor{mutedpurple}{RGB}{148,103,189}
\definecolor{safegreen}{RGB}{44,160,44}
\definecolor{amber}{RGB}{255,195,0}
\definecolor{carlaPrimary}{HTML}{1A237E}
\definecolor{carlaLight}{HTML}{E8EAF6}
\definecolor{sharcPrimary}{HTML}{1B5E20}
\definecolor{sharcLight}{HTML}{E8F5E9}
\definecolor{scarabPrimary}{HTML}{BF360C}
\definecolor{scarabLight}{HTML}{FBE9E7}
\definecolor{arrowFwd}{HTML}{1565C0}
\definecolor{arrowRev}{HTML}{C62828}
\definecolor{txtMain}{HTML}{212121}
\definecolor{txtSub}{HTML}{546E7A}

\newcommand{\R}{\mathbb{R}}

\newcommand{\calU}{\mathcal{U}}
\newcommand{\calH}{\mathcal{H}}
\newcommand{\calW}{\mathcal{W}}
\newcommand{\calT}{\mathcal{T}}
\newcommand{\Sharc}{\textsc{Sharc}}
\newcommand{\Scarab}{\textsc{Scarab}}

\newif\ifshowchanges
\showchangesfalse
\definecolor{changecolor}{RGB}{0,70,200}
\newcommand{\new}[1]{\ifshowchanges{\color{changecolor}#1}\else{#1}\fi}

\newcommand{\codeurl}{https://github.com/pwintz/sharc/tree/sharc-drive-v1}

\begin{document}

\title{\Sharc{}-Drive: Hardware-Aware Simulation for Real-Time Autonomous Driving%
\thanks{\new{An earlier version of this work was presented at the RoboARCH
Workshop, IEEE International Conference on Robotics and Automation (ICRA), 2026.}}%
\thanks{\new{Code:} \url{\codeurl}}%
\thanks{\new{Website:} \url{ https://yasinsonmez.github.io/sharc-drive}}%
}

\author{%
\IEEEauthorblockN{\new{Yasin Sonmez, Shengmin Liu, Tyler Brady, Yash Mathur,
Malavikha Sudarshan, and Murat Arcak}}
\vspace{3pt}
\IEEEauthorblockA{\new{University of California, Berkeley}}}

\maketitle

\begin{abstract}
Control algorithms for autonomous vehicles are often designed assuming instantaneous computation, while processor architectures are typically evaluated on generic workloads. When a controller runs on constrained embedded hardware, the computation time may exceed the sampling period, causing deadline misses that degrade performance and can compromise safety.
We present a co-simulation framework that couples
\Sharc{} (Simulator for Hardware Architecture and Real-time
Control) with the CARLA driving simulator to evaluate how hardware
  and controller design choices jointly affect closed-loop safety.
The framework simulates the controller on a
parameterized cycle-accurate processor model, producing
realistic computation delays that feed back into a
high-fidelity vehicle simulation.  We evaluate
controllers across different driving scenarios and
processor configurations. Results show that the deadline miss rate depends strongly on the hardware parameters and that a high miss rate causes
collisions in safety-critical scenarios.
\end{abstract}

\section{Introduction}\label{sec:intro}
An autonomous vehicle's control loop follows a simple pattern:
sense, compute, actuate.  The critical assumption in most control
designs is that computation is instantaneous.  On a processor
running a PID controller, this assumption is reasonable\new{:} the
computation completes in microseconds.  For a more complex controller
like a nonlinear model predictive control (MPC) algorithm, however,
the computation may approach or exceed the sample period $T$.
When that occurs, the controller misses its deadline: no fresh
command is delivered, and the vehicle continues executing the
previous one.

This coupling between processor capability and control performance
is well understood in
principle~\cite{caccamo2002overruns,findeisen2011robust_delay,hespanha2007survey_ncs},
yet the two domains are typically designed in isolation.  Control
engineers assume instantaneous computation; hardware engineers
optimize for generic benchmarks. Detecting timing violations during physical prototyping can be costly and may require substantial design changes~\cite{mihalic2022hil}. Evaluating these interactions requires a simulation framework that captures plant dynamics, controller execution, and processor microarchitecture in a single closed loop. This paper presents such a framework by combining two simulators:
\begin{itemize}
  \item \textbf{\Sharc{}}~\cite{wintz2025sharc} (Simulator for
    Hardware Architecture and Real-time Control) executes a
    controller binary on a parameterized processor model via the
    Scarab cycle-accurate simulator~\cite{scarab}, producing the
    computation time $\tau_k$ \new{of each control update}.
  \item \textbf{CARLA}~\cite{dosovitskiy2017carla}, an open-source
    driving simulator built on Unreal Engine~\cite{engine2018unreal},
    provides realistic vehicle dynamics, urban road networks, and traffic.
\end{itemize}
\Sharc{} is designed around an \emph{abstract dynamics interface}:
any function mapping the current state and control to the next
state can serve as the dynamics model.  We exploit this by replacing the
default ODE integrator with CARLA's physics engine\new{,}
obtaining high-fidelity vehicle dynamics.

\new{The contributions of this paper are as follows:
(i)~a co-simulation framework in which the simulated execution time of the
controller determines when each command is applied to the vehicle;
(ii)~a replay procedure that allows \Sharc{} to re-simulate from a missed
deadline although the full state of CARLA cannot be saved and restored; and
(iii)~an evaluation of a nonlinear MPC controller in three safety-critical
driving scenarios under varying clock frequency and cache size.}

\section{\new{Related Work}}\label{sec:related}
\new{Jitterbug analyzes how timing variations affect control performance,
while TrueTime simulates the interaction between control tasks, scheduling,
communication, and plant dynamics~\cite{cervin2003control_timing}.
Other work addresses the handling of
overruns~\cite{caccamo2002overruns}, stability under consecutive deadline
misses~\cite{vreman2021bursts}, and the co-design of computation time and
control~\cite{pant2015coanytime}.}

\new{MAVBench~\cite{boroujerdian2018mavbench} characterizes the computational
demands of autonomous flight. In CARLA, Pylot~\cite{gog2021pylot} supports
the study of latency--accuracy trade-offs across the driving pipeline,
and Weng and Yun~\cite{weng2026multires} adapt the input resolution of a
neural driving policy to a latency budget. Here we hold the controller
fixed and ask how changes in hardware parameters affect
when the vehicle receives each command.}

\new{RoS\'E~\cite{nikiforov2023rose}
couples a robotics simulator with register-transfer-level (RTL) simulation.
\Sharc{}-Drive uses a parameterized microarchitectural model, so researchers
can vary processor parameters without an RTL implementation.}

\new{\Sharc{}~\cite{wintz2025sharc} estimates execution times from controller
instruction traces. To process several traces in parallel, \Sharc{}
first simulates a batch of control updates assuming that each meets
its deadline. If an update finishes late, the vehicle may follow a
different trajectory, invalidating subsequent traces. \Sharc{} then
restarts the simulation from the recorded state at the missed deadline. For an ordinary differential equation, the recorded state
provides the initial condition for restarting the integration. In CARLA,
restoring the vehicle's pose and velocity leaves the internal state of
the physics engine unspecified. Section~\ref{sec:framework} describes how we
reconstruct the scene.}

\begin{figure*}[t]
\centering
\resizebox{0.86\textwidth}{!}{%
\begin{tikzpicture}[
    >=Stealth,
    font=\sffamily,
    mainbox/.style 2 args={
        draw=#2, fill=#1,
        rounded corners=6pt,
        line width=0.9pt,
        inner sep=0pt,
    },
    headbar/.style={fill=#1, rounded corners=6pt},
    headtext/.style={
        font=\bfseries\fontsize{11}{13}\selectfont,
        text=white,
    },
    bodytext/.style={
        font=\fontsize{8}{9}\selectfont,
        text=txtMain, align=left,
    },
    fwdarrow/.style={
        -{Stealth[length=2.5mm,width=1.8mm]},
        line width=1pt, draw=arrowFwd,
    },
    revarrow/.style={
        -{Stealth[length=2.5mm,width=1.8mm]},
        line width=1pt, draw=arrowRev, densely dashed,
    },
    siglabel/.style={
        font=\sffamily\bfseries\fontsize{7}{9}\selectfont,
        text=#1, fill=white, inner sep=1.5pt, rounded corners=1pt,
    },
    siglabel/.default=txtMain,
]

\def\bw{52mm}
\def\bh{54mm}
\def\gap{20mm}

\node[mainbox={carlaLight}{carlaPrimary},
      minimum width=\bw, minimum height=\bh,
      blur shadow={shadow blur steps=6,shadow xshift=0.4mm,
                   shadow yshift=-0.6mm,shadow opacity=15}]
    (carla) at (0,0) {};
\fill[headbar=carlaPrimary]
    ([yshift=-0.45pt]carla.north west) rectangle ([yshift=-9mm]carla.north east);
\fill[carlaLight]
    ([yshift=-9mm,xshift=0.45pt]carla.north west) rectangle
    ([yshift=-9.7mm,xshift=-0.45pt]carla.north east);
\node[headtext] at ([yshift=-4.8mm]carla.north) {CARLA Simulator};
\node[inner sep=0pt] (carlaimg) at ([yshift=1mm]carla.center)
    {\includegraphics[width=46mm,height=24mm,clip,trim=0 40 0 40]
     {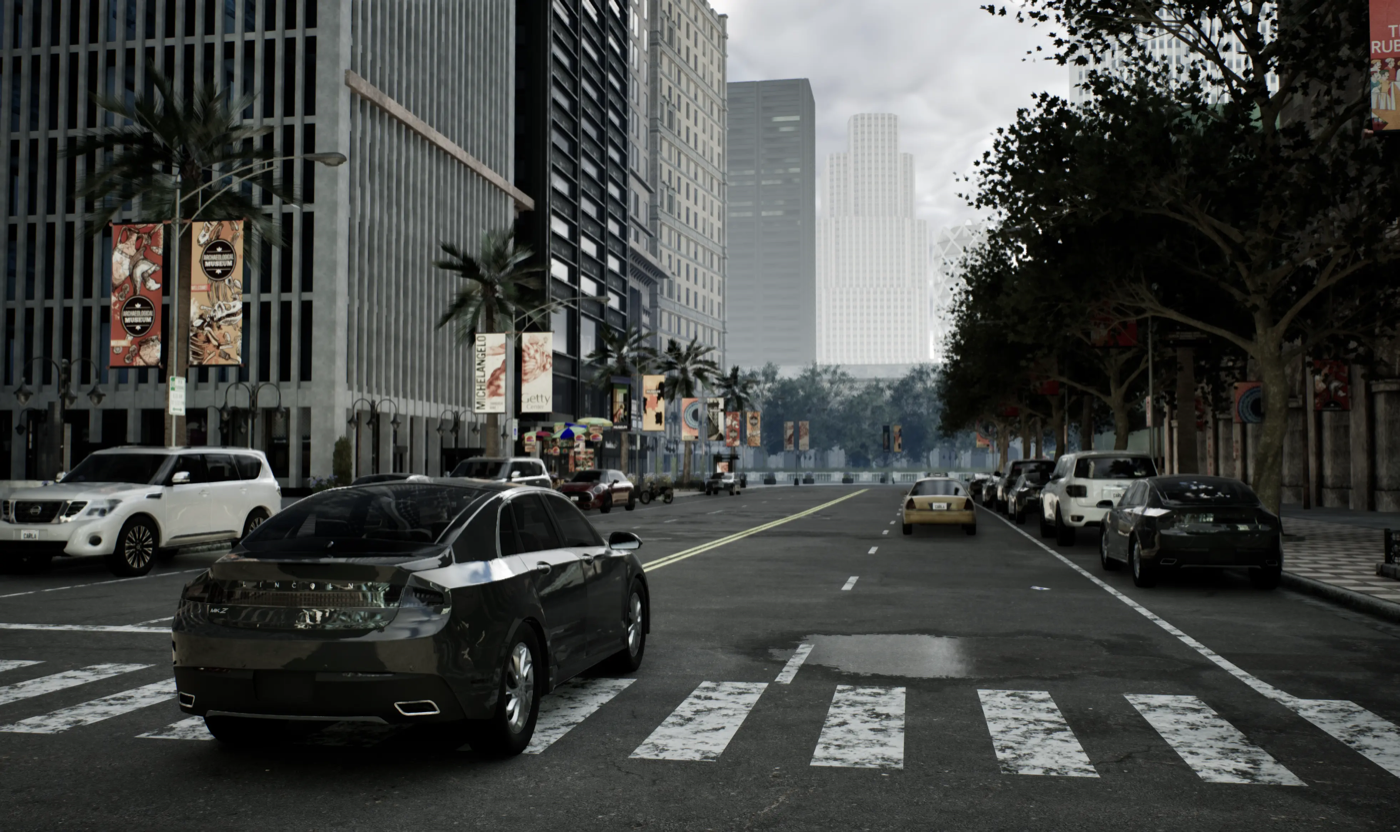}};
\draw[carlaPrimary!30,line width=0.4pt,rounded corners=2pt]
    ([shift={(-0.3mm,0.3mm)}]carlaimg.north west) rectangle
    ([shift={(0.3mm,-0.3mm)}]carlaimg.south east);
\node[bodytext,anchor=north] at ([yshift=-2mm]carlaimg.south)
    {\textcolor{carlaPrimary}{\textbullet}\; Unreal Engine physics simulation\\[1.5pt]
     \textcolor{carlaPrimary}{\textbullet}\; High-fidelity vehicle dynamics\\[1.5pt]
     \textcolor{carlaPrimary}{\textbullet}\; Urban traffic \& road network};

\node[mainbox={sharcLight}{sharcPrimary},
      minimum width=\bw, minimum height=\bh,
      right=\gap of carla,
      blur shadow={shadow blur steps=6,shadow xshift=0.4mm,
                   shadow yshift=-0.6mm,shadow opacity=15}]
    (sharc) {};
\fill[headbar=sharcPrimary]
    ([yshift=-0.45pt]sharc.north west) rectangle ([yshift=-9mm]sharc.north east);
\fill[sharcLight]
    ([yshift=-9mm,xshift=0.45pt]sharc.north west) rectangle
    ([yshift=-9.7mm,xshift=-0.45pt]sharc.north east);
\node[headtext] at ([yshift=-4.8mm]sharc.north) {SHARC};
\node[inner sep=0pt] (sharcimg) at ([yshift=1mm]sharc.center)
    {\includegraphics[width=46mm,height=24mm,clip]
     {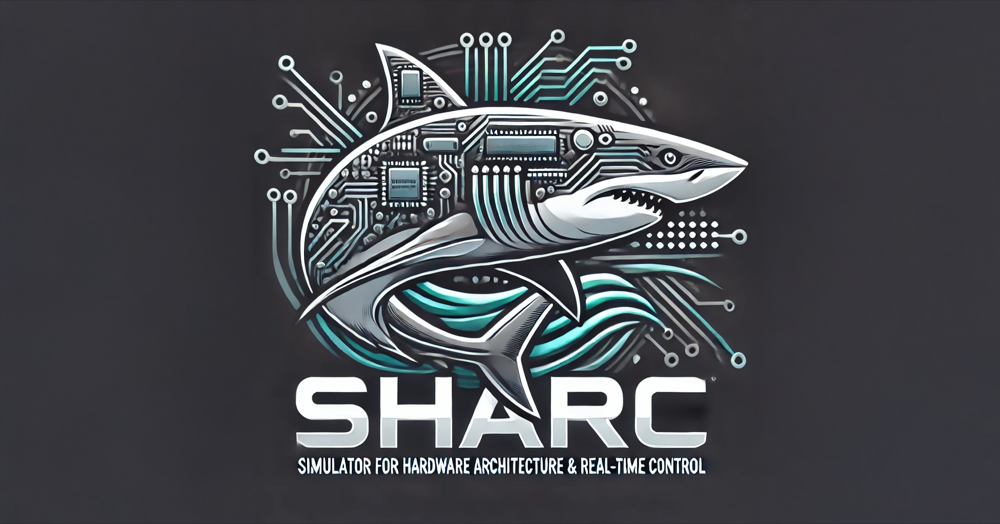}};
\draw[sharcPrimary!30,line width=0.4pt,rounded corners=2pt]
    ([shift={(-0.3mm,0.3mm)}]sharcimg.north west) rectangle
    ([shift={(0.3mm,-0.3mm)}]sharcimg.south east);
\node[bodytext,anchor=north] at ([yshift=-2mm]sharcimg.south)
    {\textcolor{sharcPrimary}{\textbullet}\; Zero-Order Hold policy\\[1.5pt]
     \textcolor{sharcPrimary}{\textbullet}\; Deadline: $\tau_k < T$ (meet/miss)\\[1.5pt]
     \textcolor{sharcPrimary}{\textbullet}\; Synchronises simulation loop};

\node[mainbox={scarabLight}{scarabPrimary},
      minimum width=\bw, minimum height=\bh,
      right=\gap of sharc,
      blur shadow={shadow blur steps=6,shadow xshift=0.4mm,
                   shadow yshift=-0.6mm,shadow opacity=15}]
    (scarab) {};
\fill[headbar=scarabPrimary]
    ([yshift=-0.45pt]scarab.north west) rectangle ([yshift=-9mm]scarab.north east);
\fill[scarabLight]
    ([yshift=-9mm,xshift=0.45pt]scarab.north west) rectangle
    ([yshift=-9.7mm,xshift=-0.45pt]scarab.north east);
\node[headtext] at ([yshift=-4.8mm]scarab.north) {Scarab $\boldsymbol{\mu}$Arch Sim};
\node[inner sep=0pt] (mpcimg) at ([yshift=1mm]scarab.center)
    {\includegraphics[width=46mm,height=24mm,clip]
     {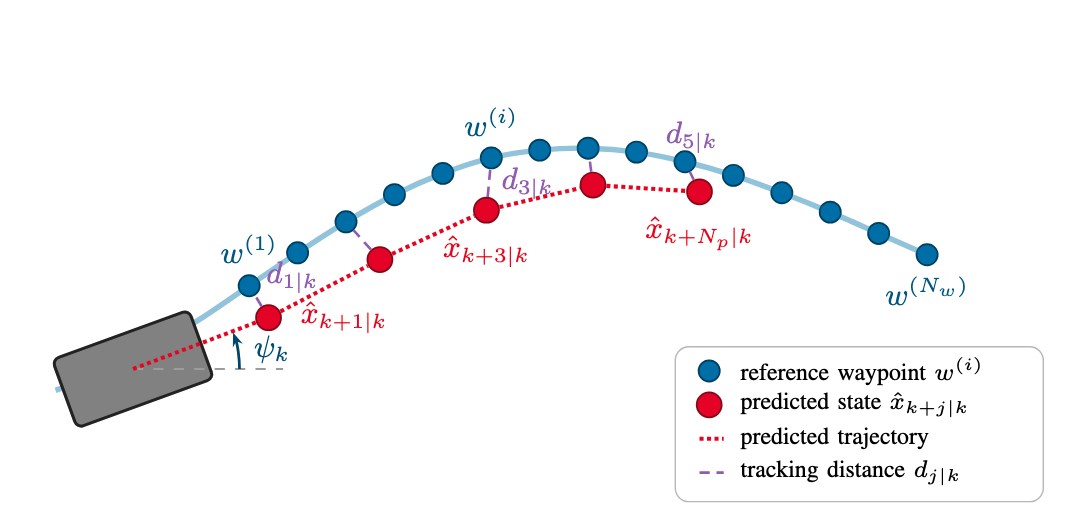}};
\draw[scarabPrimary!30,line width=0.4pt,rounded corners=2pt]
    ([shift={(-0.3mm,0.3mm)}]mpcimg.north west) rectangle
    ([shift={(0.3mm,-0.3mm)}]mpcimg.south east);
\node[bodytext,anchor=north] at ([yshift=-2mm]mpcimg.south)
    {\textcolor{scarabPrimary}{\textbullet}\; Cycle-accurate $\mu$Arch simulator\\[1.5pt]
     \textcolor{scarabPrimary}{\textbullet}\; CPU frequency, caches, DRAM\\[1.5pt]
     \textcolor{scarabPrimary}{\textbullet}\; MPC controller simulation};

\draw[fwdarrow] ([yshift=3mm]carla.east) -- ([yshift=3mm]sharc.west)
    node[siglabel=arrowFwd,midway,above=0.8mm] {\new{Obs. $y_k$}};
\draw[revarrow] ([yshift=-3mm]sharc.west) -- ([yshift=-3mm]carla.east)
    node[siglabel=arrowRev,midway,below=0.8mm] {Control $u_k$};

\draw[fwdarrow] ([yshift=3mm]sharc.east) -- ([yshift=3mm]scarab.west)
    node[siglabel=arrowFwd,midway,above=0.8mm] {\new{$y_k, \calH$}};
\draw[revarrow] ([yshift=-3mm]scarab.west) -- ([yshift=-3mm]sharc.east)
    node[siglabel=arrowRev,midway,below=0.8mm] {$\tau_k$,\; $\tilde{u}_{k+1}$};

\end{tikzpicture}
}
\caption{Overview of \Sharc{}-Drive co-simulation framework. CARLA provides high-fidelity driving environments, \Sharc{} orchestrates the control loop with zero-order hold timing, and \new{Scarab estimates the execution time $\tau_k$ of each control update from its instruction trace}.}
\label{fig:overview}
\end{figure*}
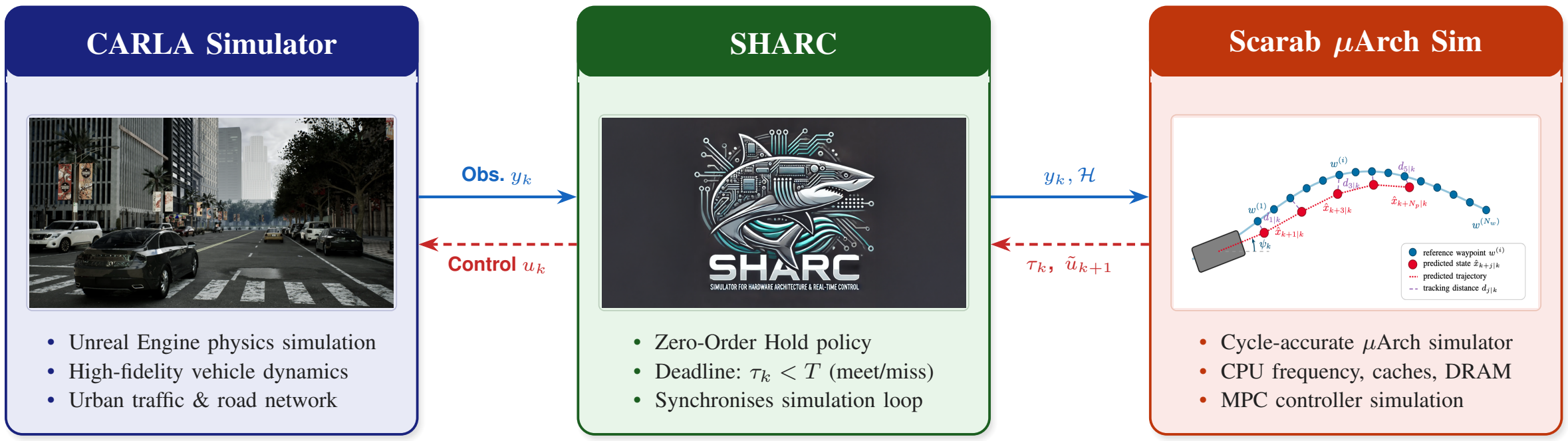

\section{Problem Formulation}\label{sec:model}
Consider a discrete-time system with state $x_k \in \R^{n}$ \new{and}
control input $u_k \in \R^{m}$, sampled at times $t_k = kT$ with period
$T > 0$:
\begin{equation}\label{eq:dt}
  \new{x_{k+1} = f(x_k, u_k).}
\end{equation}
\new{In CARLA, $x_k$ denotes the full simulation state, including the
internal state of the physics engine and the states of all actors.}
The map~$f$ may be evaluated by an ODE integrator, a physics
engine (e.g., CARLA), or any black-box simulator\new{;} \Sharc{}
is agnostic to the implementation of~$f$.
\new{When an update starts at $t_k$, the controller receives the observation
$y_k=h(x_k)$ and computes $\tilde{u}_{k+1}=g(t_k,y_k)$. In our experiments, $y_k$ includes the ego vehicle state, route
waypoints, and any observed obstacle position.}
The computation requires $\tau_k > 0$ seconds. \new{We write
$\tau_k=\calT(g,y_k,\calH)$ to emphasize its dependence on the controller,
its observation, and the hardware configuration~$\calH$.}
For MPC~\cite{rawlings2017mpc}, $\calT$ depends on~$y_k$
through the optimization \new{problem to be solved}
and on~$\calH$ through instruction throughput \new{and memory latency}.
Evaluating $\calT$ analytically is intractable for nontrivial
controllers on realistic processors.  \new{Section~\ref{sec:framework} describes how \Sharc{} estimates $\tau_k$.}

\begin{figure}[t]
\centering
\resizebox{0.95\columnwidth}{!}{%
\begin{tikzpicture}[font=\small, >=Stealth, x=1.45cm, y=1cm]
  \foreach \i/\l in {0/$t_k$,1/$t_{k+1}$,2/$t_{k+2}$,3/$t_{k+3}$,4/$t_{k+4}$} {
    \draw[black!25, densely dashed] (\i,-1.55) -- (\i,1.0);
    \node at (\i,-1.85) {\l};
  }
  \draw[->, black!70] (-0.1,-1.55) -- (4.75,-1.55);
  \node[anchor=east] at (-0.15,0.55) {Processor};
  \draw[fill=steelblue!35, draw=steelblue] (0,0.3) rectangle (0.6,0.8);
  \node at (0.3,0.55) {$\tau_k$};
  \draw[fill=mutedred!30, draw=mutedred] (1,0.3) rectangle (2.5,0.8);
  \node at (1.75,0.55) {$\tau_{k+1} > T$};
  \draw[fill=steelblue!35, draw=steelblue] (3,0.3) rectangle (3.65,0.8);
  \node at (3.32,0.55) {$\tau_{k+3}$};
  \draw[->, steelblue, thick] (0.6,0.3) -- (0.98,-0.42);
  \draw[->, mutedred, thick] (2.5,0.3) -- (2.98,-0.42);
  \draw[->, steelblue, thick] (3.65,0.3) -- (3.98,-0.42);
  \node[anchor=east] at (-0.15,-0.75) {Vehicle input};
  \draw[fill=black!6, draw=black!50] (0,-1.05) rectangle (1,-0.45) node[midway] {$u_k$};
  \draw[fill=black!6, draw=black!50] (1,-1.05) rectangle (3,-0.45) node[midway] {$\tilde{u}_{k+1}$ (held)};
  \draw[fill=black!6, draw=black!50] (3,-1.05) rectangle (4,-0.45) node[midway] {$\tilde{u}_{k+2}$};
  \draw[fill=black!6, draw=black!50] (4,-1.05) rectangle (4.6,-0.45) node[midway] {$\cdots$};
\end{tikzpicture}}
\caption{\new{Timing of control updates. The update started at $t_k$ meets its
deadline and is applied at $t_{k+1}$. The update started at $t_{k+1}$ misses its deadline:
$\tilde{u}_{k+1}$ is held for a second period, and the late result
is applied at $t_{k+3}$.}}
\label{fig:timing}
\end{figure}
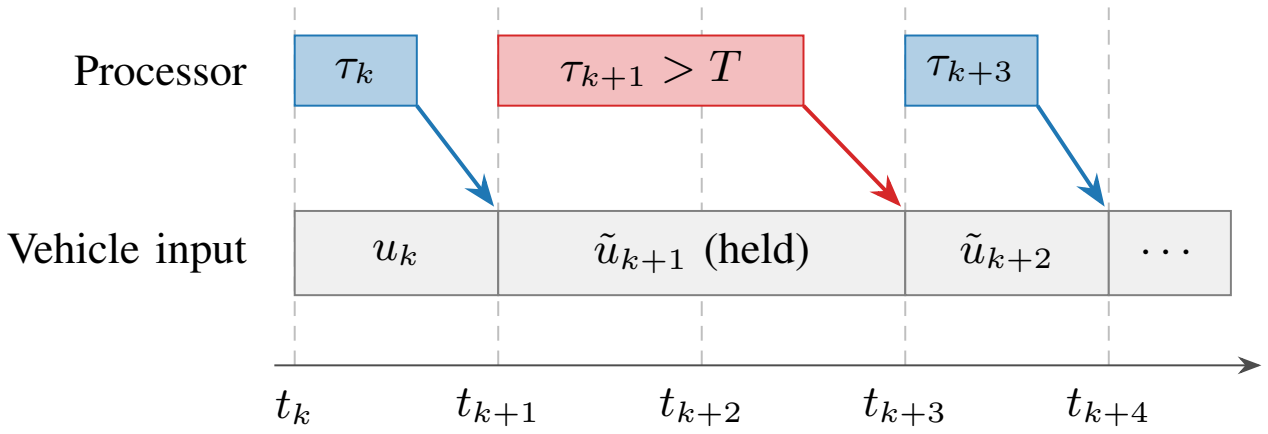

\new{The control input follows a zero-order hold (ZOH) rule. We apply each
command at the first sample time strictly after computation finishes.
An update started at~$t_k$ therefore takes effect after
\begin{equation}\label{eq:dk}
  d_k = \lfloor \tau_k / T \rfloor + 1
\end{equation}
sample periods, and the previous input is held until then:
\begin{equation}\label{eq:zoh}
  u_{k+i} = \begin{cases}
    u_k             & \text{if } 1 \le i < d_k, \\[2pt]
    \tilde{u}_{k+1} & \text{if } i = d_k.
  \end{cases}
\end{equation}
The deadline is met if $\tau_k < T$, in which case $d_k = 1$, and missed if
$\tau_k \ge T$. After a miss, the late result is applied at time $t_{k+d_k}$, and
only then does the next update start (Fig.~\ref{fig:timing}). The
\emph{miss rate}~$\rho$ is the fraction of simulation steps for which
the computation in progress takes at least one sampling period.}

Because $\tau_k$ depends on the \new{measured output~$y_k$}, a feedback loop
emerges: the state influences computation time, which determines the
applied input, which drives the next state.  For
controllers like MPC whose solve time \new{may grow} with the tracking
error, a single miss can trigger increasingly large errors
and longer computations at subsequent steps.

\section{\new{Co-Simulation Framework}}\label{sec:framework}
\textbf{\new{Processor simulation.}} \Sharc{}~\cite{wintz2025sharc} \new{uses \Scarab{}~\cite{scarab} to
estimate execution time from the controller's instruction traces
(Fig.~\ref{fig:overview}).} \Scarab{} models
pipelines, out-of-order execution, branch prediction, multi-level caches,
and DRAM. \new{For a simulated cycle count $C_k$ and clock frequency
$\nu$, the computation time is $\tau_k=C_k/\nu$.}  The user specifies~$\calH$ via a
parameter file; sweeping the design space (e.g., varying clock
frequency or cache size) requires only
editing this file, enabling evaluation of hypothetical
processors that have not been fabricated.

\textbf{\new{Vehicle simulation.}} We integrate CARLA into \Sharc{}
by implementing a dynamics class that wraps CARLA's
synchronous API: at each step, the class applies~$u_k$,
ticks the physics engine with $\Delta t = T$, and \new{reads the next observation $y_{k+1}$}.  From \Sharc{}'s perspective, CARLA is a
black-box instantiation of~$f$ in~\eqref{eq:dt}.

\new{\textbf{Replay after a deadline miss.}
To reduce simulation time, \Sharc{} processes batches of time steps in parallel.
Each batch is first simulated under the assumption that all deadlines are met,
while the controller's instruction traces are recorded with
DynamoRIO~\cite{bruening2003dynamorio}; \Scarab{} then computes~$\tau_k$ from
the traces. If the update at step~$k$ misses its deadline, the subsequent
steps are invalid and are re-simulated according to~\eqref{eq:zoh}. For an ODE
model, this only requires restarting from~$x_k$. The state of CARLA, however,
also includes the internal state of the physics engine and all other actors,
and cannot be saved and restored in full. We therefore reset the scene and
replay the logged inputs from $t=0$ to step~$k$, setting the pose and velocity of
every actor to their logged values after each tick to prevent the accumulation of numerical
differences.}

\section{\new{Model Predictive Controller}}\label{sec:controller}
We evaluate a nonlinear MPC controller implemented in C++
using the \texttt{libmpc++} library~\cite{piccinelli_libmpc}
with the SLSQP solver~\cite{kraft1988slsqp}.
The ego vehicle state is
$\new{z_k} = (p_x,\, p_y,\, \psi,\, v)^\top \in \R^4$
(position, heading, speed) and the \new{decision variable is
$u = (a, \delta)^\top$ (acceleration, steering angle), which is converted to
CARLA's throttle, brake, and steering commands}.
The internal prediction model is a kinematic bicycle
model~\cite{rajamani2012vehicle} \new{with wheelbase~$L$},
\begin{equation}\label{eq:bicycle}
\new{\dot{z}} =
\begin{bmatrix}
v\cos\psi \;\;
v\sin\psi \;\;
(v/L)\tan\delta \;\;
a
\end{bmatrix}^\top\!\!,
\end{equation}
\new{which is} discretized with sample period~$T$ \new{to obtain
$z_{j+1|k} = F(z_{j|k}, u_{j|k})$. The subscript $j|k$ denotes the prediction
of step $k+j$ made at step~$k$.}

\begin{figure}[h!]
  \centering
  \resizebox{\columnwidth}{!}{%
  \begin{tikzpicture}[
      >=Stealth,
      wp/.style={circle, fill=steelblue, draw=steelblue!60!black,
        line width=0.5pt, inner sep=2.2pt},
      pred/.style={circle, fill=mutedred, draw=mutedred!60!black,
        line width=0.5pt, inner sep=2.6pt},
      car/.style={rectangle, draw=black!85, line width=0.9pt,
        fill=gray!90, minimum width=15mm, minimum height=7.5mm,
        rounded corners=2pt},
      dist/.style={densely dashed, mutedpurple, line width=0.75pt},
      refpath/.style={steelblue, line width=1.6pt, opacity=0.40},
      predpath/.style={mutedred, line width=1.2pt, densely dotted},
      veloc/.style={-{Stealth[length=5pt]}, line width=1.3pt, safegreen!80!black},
      refline/.style={black!35, dashed, line width=0.6pt},
      anglearc/.style={steelblue!65!black, line width=0.8pt,
        -{Stealth[length=4pt]}},
      annot/.style={font=\small},
    ]

    \foreach \i/\wx/\wy in {
       5/2.0/1.08,   6/2.5/1.42,   7/3.0/1.74,   8/3.5/2.02,
       9/4.0/2.24,  10/4.5/2.40,  11/5.0/2.48,  12/5.5/2.50,
      13/6.0/2.46,  14/6.5/2.36,  15/7.0/2.22,  16/7.5/2.04,
      17/8.0/1.84,  18/8.5/1.62,  19/9.0/1.40} {
      \node[wp] (w\i) at (\wx,\wy) {};
    }

    \node[annot, steelblue!80!black, above=3pt] at (w5)  {$w^{(1)}$};
    \node[annot, steelblue!80!black, above=3pt] at (w10) {$w^{(i)}$};
    \node[annot, steelblue!80!black, below=3pt] at (w19) {$w^{(N_w)}$};

    \draw[refpath]
      plot[smooth, tension=0.50] coordinates {
        (0.0,0.00) (0.5,0.19) (1.0,0.44) (1.5,0.74)
        (2.0,1.08) (2.5,1.42) (3.0,1.74) (3.5,2.02)
        (4.0,2.24) (4.5,2.40) (5.0,2.48) (5.5,2.50)
        (6.0,2.46) (6.5,2.36) (7.0,2.22) (7.5,2.04)
        (8.0,1.84) (8.5,1.62) (9.0,1.40)
      };

    \node[car, rotate=20] (ego) at (0.80, 0.22) {};

    \draw[refline] (ego.center) -- ++(0:1.55);

    \draw[anglearc]
      ($(ego.center)+(1.10,0)$) arc (0:20:1.10)
      node[midway, below right=-8pt and 1pt, annot,
        steelblue!70!black] {$\psi_k$};

    \node[pred] (p1) at (2.20, 0.75) {};
    \node[pred] (p2) at (3.35, 1.35) {};
    \node[pred] (p3) at (4.45, 1.86) {};
    \node[pred] (p4) at (5.55, 2.12) {};
    \node[pred] (p5) at (6.65, 2.05) {};

    \draw[predpath] (ego.center) -- (p1) -- (p2) -- (p3) -- (p4) -- (p5);

    \node[annot, mutedred, right=2pt of p1]  {\new{$z_{1|k}$}};
    \node[annot, mutedred, below=0pt of p3]  {\new{$z_{3|k}$}};
    \node[annot, mutedred, below=0pt of p5]  {\new{$z_{N|k}$}};

    \draw[dist] (p1) -- (w5)
      node[midway, above right=-2pt, annot, mutedpurple] {$d_{1|k}$};
    \draw[dist] (p2) -- (w7);
    \draw[dist] (p3) -- (w10)
      node[midway, right=0pt, annot, mutedpurple] {$d_{3|k}$};
    \draw[dist] (p4) -- (w12);
    \draw[dist] (p5) -- (w14)
      node[midway, above=3pt, annot, mutedpurple] {$d_{5|k}$};

    \begin{scope}[shift={(4.75,-0.55)}]
      \draw[black!25, rounded corners=4pt, fill=white, fill opacity=0.92]
        (-0.25,-0.40) rectangle (3.55, 1.20);

      \node[wp] at (0.10, 0.95) {};
      \node[font=\scriptsize, anchor=west] at (0.30, 0.95)
        {reference waypoint $w^{(i)}$};

      \node[pred] at (0.10, 0.60) {};
      \node[font=\scriptsize, anchor=west] at (0.30, 0.60)
        {predicted state \new{$z_{j|k}$}};

      \draw[predpath] (0.0, 0.25) -- (0.25, 0.25);
      \node[font=\scriptsize, anchor=west] at (0.30, 0.25)
        {predicted trajectory};

      \draw[dist] (0.0,-0.10) -- (0.25,-0.10);
      \node[font=\scriptsize, anchor=west] at (0.30,-0.10)
        {tracking distance $d_{j|k}$};
    \end{scope}

  \end{tikzpicture}%
  }
  \caption{\new{MPC waypoint tracking. The bicycle model predicts $N$ future
  states (\textcolor{mutedred}{red}) from the current state. The path cost
  penalizes the distance $d_{j|k}$ (\textcolor{mutedpurple}{purple}) from each
  predicted position to the nearest waypoint
  (\textcolor{steelblue}{blue}).}}
  \label{fig:mpc_waypoints}
\end{figure}
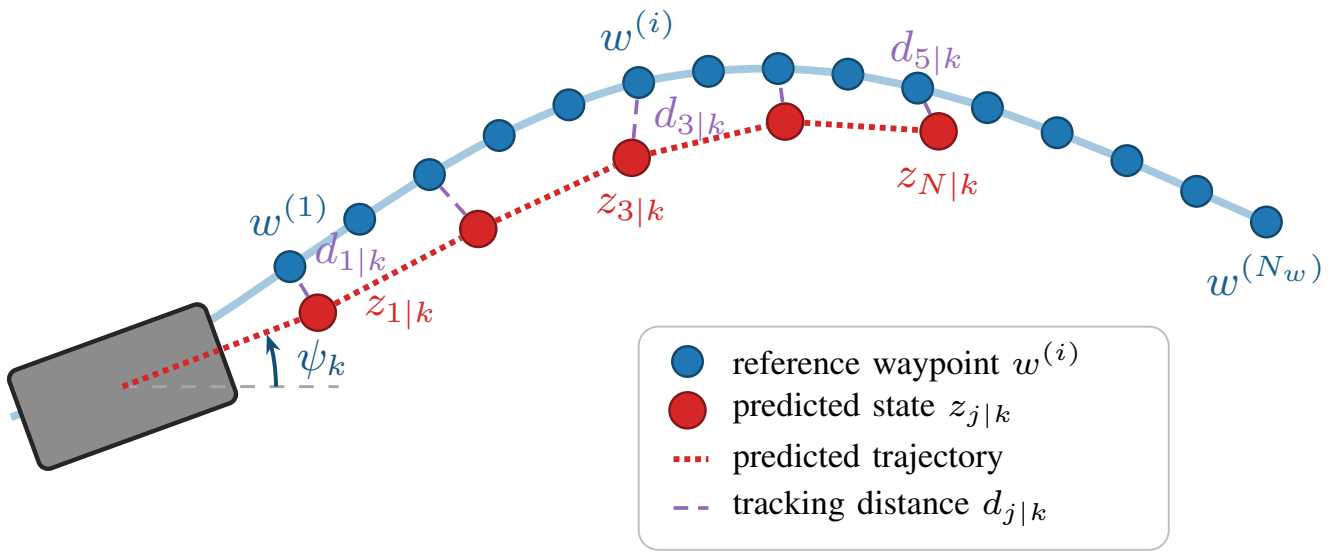

\new{At each update, the controller observes the ego vehicle state $z_k$,
the route planner's waypoints $\calW_k=\{w^{(i)}\}_{i=1}^{N_w}$,
and the obstacle position $o_k$ when an obstacle is present.
It solves the following optimization problem:}
\new{
\begin{subequations}\label{eq:mpc}
\begin{align}
  \min_{u_{0|k},\ldots,u_{N-1|k}} \quad & J_k \label{eq:mpc_obj}\\
  \text{s.t.} \quad
  & z_{0|k} = z_k, \label{eq:mpc_init}\\
  & z_{j+1|k} = F(z_{j|k}, u_{j|k}), && 0 \le j < N, \label{eq:mpc_dyn}\\
  & u_{j|k} \in \calU, && 0 \le j < N, \label{eq:mpc_input}\\
  & \|p_{j|k} - o_k\| \ge r_{\mathrm{safe}}, && 1 \le j \le N, \label{eq:mpc_obs}\\
  & |e(p_{j|k})| \le e_{\max}, && 1 \le j \le N, \label{eq:mpc_lane}
\end{align}
\end{subequations}
where $N$ is the prediction horizon and $p_{j|k}$ is the predicted position.
The cost~\eqref{eq:mpc_obj} is
\begin{equation}\label{eq:mpc_cost}
\begin{aligned}
  J_k = {}& \sum_{j=1}^{N} \gamma^j
      \left[ q_d\, d_{j|k}^2 + q_v (v_{j|k} - v^{\mathrm{ref}}_k)^2 \right] \\
   & + \sum_{j=0}^{N-1} \left[ \gamma^j u_{j|k}^\top R\, u_{j|k}
      + r_{\Delta} (\delta_{j|k} - \delta_{j-1|k})^2 \right],
\end{aligned}
\end{equation}
where $d_{j|k} = \min_i \|p_{j|k} - w^{(i)}\|$ is the distance to the nearest
waypoint (Fig.~\ref{fig:mpc_waypoints}), $v^{\mathrm{ref}}_k$ is the
reference speed, which decreases as the vehicle approaches an obstacle,
$\delta_{-1|k}$ is the previously computed steering angle, $\gamma \in (0,1)$ is a
discount factor, and $q_d$, $q_v$, $R$, and $r_\Delta$ are weights.}

\new{The prediction starts from the measured state $z_k$ and follows the
discretized bicycle model~\eqref{eq:mpc_dyn} without compensating for
computation delay. The set~$\calU$ in~\eqref{eq:mpc_input}
bounds acceleration and steering. When an obstacle is present,
\eqref{eq:mpc_obs} constrains the predicted positions to remain at least
$r_{\mathrm{safe}}$ from its current position~$o_k$ throughout the horizon.
Constraint~\eqref{eq:mpc_lane} bounds the lateral deviation~$e$ from the
lane center. The controller returns the first input $\tilde{u}_{k+1}=u_{0|k}$.
If the solver fails to find a feasible solution, the controller instead
commands maximum braking with zero steering. In either case,
\eqref{eq:zoh} determines when the command takes effect.}

\section{Experiments}\label{sec:experiments}

\textbf{Scenarios and hardware configurations.} We design three
safety-critical driving scenarios on CARLA's Town10HD map with sample
period $T = 0.1$\,s:
(1) right turn at a T-intersection, testing path tracking through high
curvature; (2) lead-vehicle stop, where the
ego must brake behind a decelerating vehicle; and (3) pedestrian
crossing, requiring emergency braking. \new{We use a processor model based on the Intel Kaby Lake microarchitecture}~\cite{wikichip_kabylake}. Each scenario is
evaluated at three clock frequencies: $4$\,GHz, $400$\,MHz, and
$200$\,MHz while holding all other \new{microarchitectural} parameters fixed.
\new{In a second sweep, the clock frequency is fixed at 400\,MHz and the
first-level (L1) data cache is reduced from its default size of 32\,KB to 1\,KB. The MPC
parameters are identical across all processors. The controller has access
to the exact ego vehicle state and runs on a dedicated processor.
Each table entry reports a single run.}
Videos of all three scenarios are available on the project webpage.

\begin{table}[h!]
  \centering
  \caption{Metrics across driving scenarios and
    \new{clock frequencies}. \new{$\rho$: miss rate; $\bar{\tau}$: mean computation time;
    Feas.: fraction of updates with a feasible solution.}}
  \label{tab:results}
  \scriptsize
  \setlength{\tabcolsep}{2.2pt}
  \begin{tabular*}{\columnwidth}{@{\extracolsep{\fill}}lcccccccc@{}}
    \toprule
    \textbf{Scenario} & \textbf{Clock}
    & \multicolumn{3}{c}{\textbf{Timing \& \new{Safety}}}
    & \multicolumn{2}{c}{\textbf{Optimizer}}
    & \multicolumn{2}{c}{\textbf{Error (RMSE)}} \\
    \cmidrule(lr){3-5}\cmidrule(lr){6-7}\cmidrule(lr){8-9}
    & & $\rho \downarrow$ & $\bar{\tau}\downarrow$ & Coll.
    & MPC & Feas. $\uparrow$ & Pos. $\downarrow$ & Spd $\downarrow$ \\
    & (MHz) & (\%) & (ms) & & \new{cost} & (\%) & (m) & \new{(m/s)} \\
    \midrule
    \multirow{3}{*}{\shortstack[l]{Intersection\\turn}}
      & 4000 &  0.0 &   9 & --- & 132.8 & 100 & 0.33 &  5.9 \\
      &  400 & 30.0 &  76 & --- & 168.4 &  68 & 0.89 &  9.5 \\
      &  200 & 95.7 & 153 & --- & 185.7 &  50 & 4.17 & 11.3 \\
    \midrule
    \multirow{3}{*}{\shortstack[l]{Lead\\vehicle stop}}
      & 4000 &  0.0 &   6 & \new{no}  & 359.5 &  44 & --- & --- \\
      &  400 & 31.3 &  81 & \new{no}  & 514.4 &  50 & --- & --- \\
      &  200 & 95.3 & 198 & \new{\textbf{yes}} & 712.2 &  54 & --- & --- \\
    \midrule
    \multirow{3}{*}{\shortstack[l]{Pedestrian\\crossing}}
      & 4000 &  0.0 &   9 & \new{no}  & 263.6 &  94 & --- & --- \\
      &  400 & 15.6 & 101 & \new{no}  & 310.1 &  86 & --- & --- \\
      &  200 & 98.4 & 230 & \new{\textbf{yes}} & 227.4 &  85 & --- & --- \\
    \bottomrule
  \end{tabular*}
\end{table}

\textbf{\new{Effect of clock frequency.}} Table~\ref{tab:results} summarizes the results.
At the fast baseline (4\,GHz), the MPC controller
completes every computation within the 100\,ms sample
period \new{with no collisions}.  As the clock frequency
is reduced to 400\,MHz, \new{15.6--31.3\%} of steps incur
deadline misses: stale inputs are held via ZOH, causing the
vehicle to overshoot the turn (position RMSE increases from
0.33\,m to 0.89\,m in the turning scenario).

\begin{figure}[t]
\centering
\includegraphics[width=0.76\columnwidth]{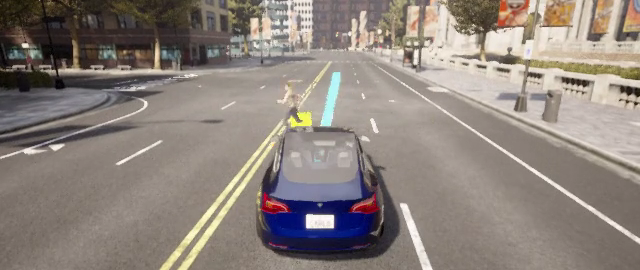}\\[2pt]
\includegraphics[width=0.76\columnwidth]{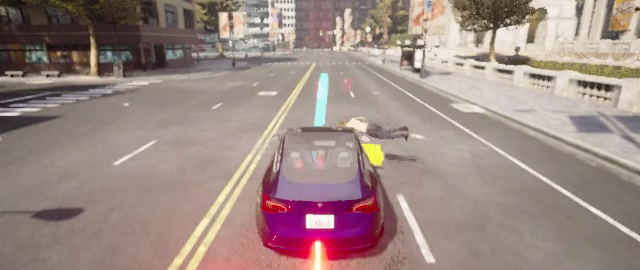}
\caption{\new{Pedestrian crossing at $t = 2.2$\,s with the processor at 4\,GHz (top) and
200\,MHz (bottom). At 4\,GHz the vehicle brakes and the pedestrian crosses safely; at
200\,MHz the vehicle brakes too late and hits the pedestrian.}}
\label{fig:strip}
\end{figure}

At 200\,MHz, \new{the miss rate exceeds 95\% in all three scenarios.} \new{Mean computation times range from 153 to 230\,ms,
compared with a sampling period of 100\,ms.} In the
turning scenario the position RMSE rises to 4.17\,m, and the
vehicle drifts into the opposing lane. In the \new{pedestrian scenario},
the delayed response prevents timely braking
and results in a collision \new{(Fig.~\ref{fig:strip})}. In the lead-vehicle
scenario, the fast controller \new{steers slightly to the right and stops
behind the lead vehicle. The slower controller reacts too late},
resulting in a collision.

\new{\textbf{Effect of cache size.}
At 400\,MHz, reducing the L1 data cache from 32 to 1\,KB increased
the miss rate in all three scenarios (Table~\ref{tab:cache}).
The largest increase occurred at the pedestrian crossing, from 12.5\%
to 57.8\%. The only collision occurred with a 2\,KB cache, where
the miss rate was 37.5\%. With a 1\,KB cache, the vehicle avoided the
pedestrian despite missing more deadlines. These runs illustrate why
the miss rate alone can be misleading when assessing collision avoidance.}

\begin{table}[h!]
  \centering
  \caption{\new{Effect of L1 data cache size at 400\,MHz ($\dagger$: collision).}}
  \label{tab:cache}
  \scriptsize
  \setlength{\tabcolsep}{2.2pt}
  \begin{tabular*}{\columnwidth}{@{\extracolsep{\fill}}lcccccccc@{}}
    \toprule
    & \multicolumn{4}{c}{\textbf{Miss rate} $\rho$ (\%)}
    & \multicolumn{4}{c}{\textbf{Mean comp. time} $\bar{\tau}$ (ms)} \\
    \cmidrule(lr){2-5}\cmidrule(l){6-9}
    \textbf{L1 data cache (KB)} & 32 & 4 & 2 & 1 & 32 & 4 & 2 & 1 \\
    \midrule
    Intersection turn   & 32.8 & 37.1 & 37.1 & 37.1 &  76 &  79 &  82 &  82 \\
    Lead vehicle stop   & 31.3 & 32.8 & 39.0 & 39.0 &  81 &  87 & 102 &  99 \\
    Pedestrian crossing & 12.5 & 12.5 & 37.5$^\dagger$ & 57.8 & 102 & 109 & 156$^\dagger$ & 112 \\
    \bottomrule
  \end{tabular*}
\end{table}

\section{\new{Conclusion}}\label{sec:conclusion}
\new{We presented \Sharc{}-Drive, a co-simulation framework that couples
cycle-accurate processor simulation with the CARLA driving simulator.} \new{Future work will include repeated trials with
randomized scenarios, controllers that compensate for computation delay, and processor
models representative of automotive hardware.}

\section*{\new{Acknowledgment}}
\new{We thank Paul K. Wintz and the developers of \Sharc{} and \Scarab{}.}

\bibliographystyle{IEEEtran}
\bibliography{references}

\end{document}